\documentclass[10pt,twocolumn,letterpaper]{article}

\usepackage{cvpr}      % To produce the REVIEW version
\usepackage{booktabs}
\usepackage{multirow}
\usepackage{graphicx}

\usepackage{cuted} %< for strip environment

\usepackage{currfile} %< for \currfilebase macro

\usepackage{caption} %< for "\captionof" commands (teaser)
\definecolor{cvprblue}{rgb}{0.21,0.49,0.74}
\usepackage[pagebackref,breaklinks,colorlinks,allcolors=cvprblue]{hyperref}

\def\confName{CVPR}
\def\confYear{2027}

\title{RACR: Risk-Aware Critique and Revision of Soft Labels for Dynamic Facial Expression Recognition}

\author{
Bo Jiang \quad
Quan Yuan \quad
Wanru Song \quad
Feng Liu\\
Nanjing University of Posts and Telecommunications\\
}

\begin{document}
\maketitle
\begin{abstract}

Dynamic Facial Expression Recognition (DFER) is inherently challenged by ambiguous facial expressions, for which conventional hard labels fail to capture the underlying emotional uncertainty. Soft labels provide a more expressive representation of such ambiguity, yet their manual annotation is costly, while fully automated annotation with Multi-modal Large Language Models (MLLMs) may compromise label reliability. To address these challenges, we propose \textbf{RACR}, a \textbf{R}isk-\textbf{A}ware \textbf{C}ritique and \textbf{R}evision framework for generating reliable soft labels in DFER. RACR first employs an MLLM annotator to generate initial emotion distributions, followed by two independent MLLM critics that assess annotation risks from complementary perspectives of hard-label correctness and soft-label distribution quality. Based on the estimated risks, potentially unreliable samples are prioritized for human review and revision under a limited annotation budget. Extensive experiments on DFEW, FERV39K, and MAFW systematically compare single-critic and multiple-critic strategies, as well as the effectiveness of hard-label and soft-label risks in identifying annotation errors. The results reveal that hard-label risk generally provides a more effective signal for guiding soft-label revision. Our study provides a practical framework for improving the reliability of soft-label annotations in DFER with limited human effort, offering a potential approach to exploring the effectiveness of human-machine collaborative annotation in DFER. We will publicly release the resulting annotations to facilitate future research on soft-label-based DFER.
\end{abstract}    
\section{Introduction}
\label{sec:intro}

\begin{figure}[t]
    \centering
    \includegraphics[width=\columnwidth]
    {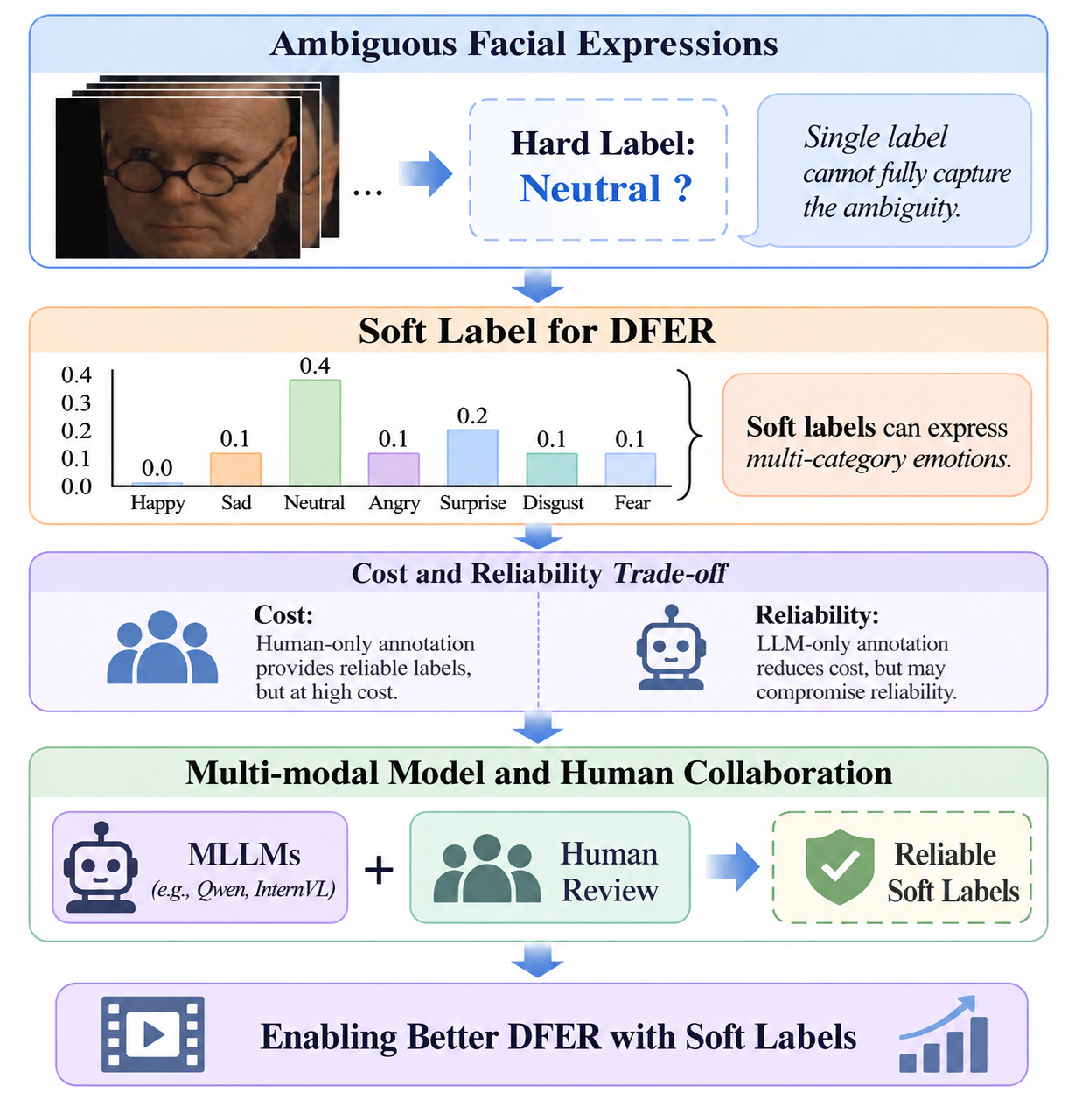}
    \caption{Ambiguous facial expressions in DFER cannot be fully represented by conventional hard labels. Soft labels provide a more expressive representation of emotion ambiguity. We therefore explore the collaboration between multi-modal large language models and human reviewers to construct reliable soft-label annotations, paving the way for future soft-label-based DFER training.}
    \label{fig:introduction_motivation}
\end{figure}

Dynamic Facial Expression Recognition (DFER) aims to recognize human emotions from facial video sequences by capturing both spatial appearance and temporal expression dynamics. As an important component of affective computing, DFER has broad applications in human-computer interaction, intelligent education, healthcare, and behavioral analysis\cite{1,2}. Compared with static facial expression recognition, DFER requires models to capture subtle facial movements and their temporal evolution, making it particularly challenging in unconstrained environments. Factors such as illumination variations, head pose changes, occlusions, and individual differences further complicate emotion recognition. Moreover, facial expressions are often ambiguous, subtle, or mixed, making it difficult to assign a single categorical label to each video. Consequently, the reliability of annotations has become an important factor affecting the development of robust DFER systems.

Traditional DFER datasets predominantly rely on hard labels, which assign each video to a single emotion category. However, such annotations may fail to capture the inherent ambiguity and diversity of human emotional expressions\cite{46,47}. Soft labels, represented as probability distributions over multiple emotion categories, provide richer supervisory information by describing the relative presence of different emotions.\cite{3,26} They have demonstrated considerable potential in various recognition tasks, particularly in scenarios involving ambiguous samples and subjective annotations\cite{22,23,24}. In DFER, soft labels can better reflect the uncertainty and intensity variations of facial expressions, offering a more comprehensive representation of emotional semantics than one-hot labels. Nevertheless, obtaining reliable soft labels remains challenging, as manual annotation is labor-intensive and subjective, while existing DFER datasets provide limited distributional annotations. Therefore, developing effective and scalable approaches for constructing reliable soft labels is an important step toward more trustworthy DFER.

Recently, the rapid development of Multi-modal Large Language Models (MLLMs) has opened up new possibilities for video annotation\cite{4,5,6,7,44,45}. Benefiting from their powerful visual-language understanding and instruction-following capabilities, MLLMs can analyze video content and provide semantic descriptions or structured predictions without task-specific model training. Existing studies have demonstrated their promising performance on various video understanding tasks and benchmarks\cite{4,8}. These capabilities make MLLMs attractive candidates for generating emotion annotations at scale. However, video understanding remains challenging for individual MLLMs, particularly when recognizing subtle facial expressions and capturing fine-grained temporal changes. Their predictions may also exhibit inconsistencies and uncertainty across different samples. Directly adopting MLLM-generated annotations as ground truth may therefore introduce additional errors and unreliable supervision. This motivates us to explore a human-in-the-loop annotation paradigm that combines the scalability of MLLMs with the reliability of human judgment, as shown in Figure~\ref{fig:introduction_motivation}.

To address these challenges, we propose \textbf{RACR}, a \textbf{R}isk-\textbf{A}ware \textbf{C}ritique and \textbf{R}evision framework for constructing reliable soft labels in DFER. RACR establishes a human-MLLM collaborative pipeline consisting of three stages: \textit{annotation, critique, and review}. First, an MLLM is employed to generate an initial soft-label distribution for each video. Second, two additional MLLMs independently critique the generated annotations from two complementary perspectives, estimating the risks of hard-label errors and soft-label distribution errors. Based on these risk estimates, we investigate multiple risk aggregation strategies to identify potentially unreliable annotations. Finally, under a predefined human review budget, samples with the highest estimated risks are prioritized for manual inspection and revision, while the remaining annotations are retained. By allocating human effort to the most uncertain samples, RACR aims to improve annotation quality while reducing the cost of exhaustive manual labeling.

To summarize, in this work, we make two major technical contributions:
\begin{itemize}
    \item We propose RACR, a risk-aware human-MLLM collaborative framework for reliable soft-label construction in DFER. By integrating MLLM-based annotation, dual-dimensional critique, and budget-aware human revision, RACR provides a practical paradigm for improving annotation reliability and offers insights for human-in-the-loop dataset construction.
    
    \item We conduct extensive experiments on DFEW to evaluate the effectiveness of the proposed framework, including comparisons of different risk aggregation methods and human review budgets. Furthermore, we extend the annotation process to FERV39K and MAFW, two DFER datasets without readily available soft-label annotations, and explore the construction of corresponding soft-label resources.

    \item To the best of our knowledge, no publicly available soft-label annotations currently exist for the FERV39K and MAFW datasets. So we intend to make the resulting annotations publicly available to facilitate future research on soft-label learning and trustworthy DFER.
\end{itemize}

\section{Related Work}
\label{sec:work}

\subsection{Dynamic Facial Expression Recognition}

Dynamic Facial Expression Recognition (DFER) aims to recognize human emotions from video sequences by jointly modeling facial appearance and temporal expression dynamics\cite{38,39}. Early deep learning-based approaches typically employed CNN-RNN architectures, where convolutional networks extract frame-level spatial features and recurrent networks, such as LSTMs, capture temporal dependencies\cite{30}. More recent methods have explored 3D convolutional networks\cite{31} and Transformer-based architectures\cite{12,13,32,33,34} to enhance spatiotemporal representation learning and reduce the reliance on extensive manual annotations. Additionally, visual-language pre-trained models such as CLIP\cite{14} and ALIGN\cite{15} have also been introduced into DFER, demonstrating the potential of visual-language models for dynamic expression recognition\cite{35,36}. However, facial expressions are often subtle, ambiguous, or mixed, making reliable annotation difficult and introducing potential label noise and uncertainty into existing datasets. These issues not only hinder robust model training but also highlight the importance of improving annotation quality and modeling the inherent ambiguity of facial expressions.

\begin{table*}[t]
\centering
\small
\setlength{\tabcolsep}{5pt}
\begin{tabular}{lccccccccccc}
\toprule
Dataset & Happiness & Sadness & Neutral & Anger & Surprise & Disgust & Fear & Contempt & Anxiety & Helplessness & Disappointment \\
\midrule
DFEW & 20.90 & 16.19 & 22.82 & 18.58 & 12.56 & 1.24 & 7.71 & -- & -- & -- & -- \\
FERV39K & 18.82 & 17.76 & 25.04 & 18.99 & 8.06 & 5.91 & 5.42 & -- & -- & -- & -- \\
MAFW & 13.54 & 16.03 & 12.41 & 15.15 & 11.69 & 6.97 & 6.81 & 2.57 & 9.99 & 2.86 & 1.98 \\
\bottomrule
\end{tabular}
\caption{Class distribution (\%) of the DFEW, FERV39K, and MAFW datasets. DFEW and FERV39K contain seven basic emotion categories, while MAFW covers eleven categories.}
\label{tab:dataset_class_distribution}
\end{table*}

Considering that soft labels\cite{26} can provide a natural way to represent the inherent ambiguity and intensity variations of facial expressions\cite{47,48,49}, offering richer supervisory information than conventional hard labels. Therefore, soft-label learning holds considerable potential for advancing DFER, particularly in addressing ambiguous and subtle expressions\cite{27,28,29,50,51}. Motivated by this, we investigate the construction of reliable soft labels for DFER, aiming to provide more trustworthy supervision and contribute to the development of more reliable DFER systems.

\subsection{MLLM-based Video Annotation}

With the rapid development of Multi-modal Large Language Models (MLLMs), increasing attention has been devoted to their video understanding capabilities. Existing studies have explored various technical approaches to enhance video comprehension\cite{40,41,42,43}, enabling MLLMs to perform diverse video-related tasks such as event recognition, video question answering, and temporal reasoning\cite{17,20}. Meanwhile, several benchmarks, such as MotionBench\cite{19}, MVBench\cite{16}, Video-MME\cite{18}, and TempCompass\cite{37}, have been proposed to systematically evaluate the video understanding capabilities of MLLMs from different perspectives, providing evidence of their promising potential in interpreting complex video content . Despite these advances, existing evaluations also reveal that individual MLLMs still struggle with fine-grained temporal perception and reasoning, particularly when understanding subtle changes and the evolution of events across video frames\cite{8,19}. This limitation suggests that relying on a single MLLM may be insufficient for consistently reliable video annotation, motivating the exploration of multi-model collaboration and complementary evaluation strategies.Inspired by ACT\cite{21}, this paper will explore the collaborative annotation method by multiple MLLMs\cite{25} to generate reliable soft labels for DFER.
\section{Method}
\label{sec:method}

\subsection{Initial Soft Label Generation}
\label{sec:initial_soft_label}

\begin{table}[t]
\centering
\small
\setlength{\tabcolsep}{10pt}
\begin{tabular}{lcc}
\toprule
Annotator Model & Accuracy $\uparrow$ & JSD $\downarrow$ \\
\midrule
Qwen3-VL-4B & \textbf{0.6018} & \textbf{0.4333} \\
GLM-4.6V-Flash-9B & 0.4898 & 0.4910 \\
InternVL3.5-8B & 0.5068 & 0.4837 \\
\bottomrule
\end{tabular}
\caption{Comparison of three MLLMs for initial soft-label generation. Each model independently generated soft labels for the same samples. Accuracy and Jensen--Shannon Divergence (JSD) were then calculated against the corresponding human annotations to assess hard-label and soft-label quality, respectively.}
\label{tab:annotator_model_comparison}
\end{table}

\begin{figure*}[t]
    \centering
    \includegraphics[width=\textwidth]{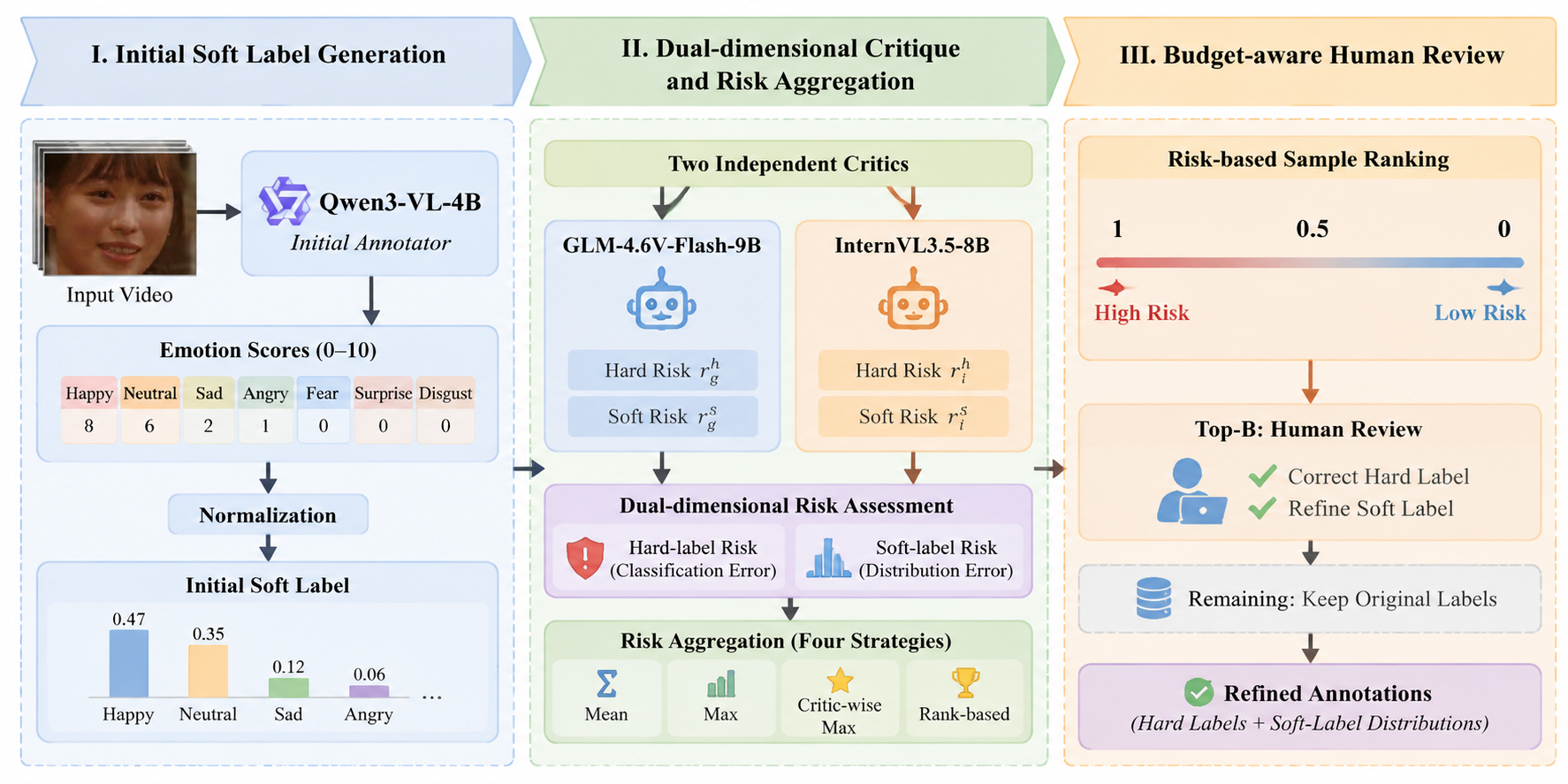}
    \caption{
        Overview of the proposed framework for reliable soft-label generation and budget-aware annotation refinement. The framework consists of three interconnected stages. (I) Initial Soft Label Generation: Qwen3-VL-4B analyzes the input video and assigns emotion scores to each category, which are subsequently normalized into an initial soft-label distribution. (II) Dual-dimensional Critique and Risk Aggregation: Two independent vision-language models, GLM-4.6V-Flash-9B and InternVL3.5-8B, assess the generated annotations from complementary hard-label and soft-label perspectives, identifying potential classification and distribution errors. Their risk assessments are then combined through multiple aggregation strategies to establish a unified sample ranking. (III) Budget-aware Human Review: Samples are ranked according to their estimated annotation risks, and only the top-(B) high-risk samples are selected for human review. Human annotators correct erroneous hard labels and refine unreliable soft-label distributions, while the original annotations of the remaining samples are retained. This process produces refined annotations under a limited human annotation budget.
    }
    \label{fig:framework}
\end{figure*}

As shown in Figure~\ref{fig:framework}(I), we first deploy three representative MLLMs, including Qwen3-VL-4B, GLM-4.6V-Flash-9B, and InternVL3.5-8B. To determine their respective roles, we first conduct preliminary annotation experiments on a small subset of the dataset and compare their annotation performance. The model achieving the best annotation quality is selected as the primary annotator, while the remaining two models serve as independent critics in the subsequent critique stage. 

\paragraph{Annotator Selection.}
To select the annotator model, we perform class-stratified sampling according to the proportion of each emotion category in the full dataset, which is presented in Table~\ref{tab:dataset_class_distribution}, and construct a representative annotation subset while preserving the original class distribution. Then we evaluate Qwen3-VL-4B\cite{52}, GLM-4.6V-Flash-9B\cite{53}, and InternVL3.5-8B\cite{54} on the same 2,000 sampled videos to identify a suitable model for initial annotation. Each model independently generates a soft-label distribution for every video under a unified
prompting protocol. We evaluate their annotation performance using
hard-label accuracy and Jensen--Shannon (JS) divergence between the
predicted soft-label distributions and the available human-annotated
distributions. As presented in Table~\ref{tab:annotator_model_comparison}, Qwen3-VL-4B
achieves the highest hard-label accuracy (0.6018) and the lowest
JS divergence (0.4333), outperforming GLM-4.6V-Flash-9B and
InternVL3.5-8B on both metrics. We therefore select Qwen3-VL-4B
as the initial annotator, while GLM-4.6V-Flash-9B and InternVL3.5-8B
serve as independent critics in the subsequent dual-dimensional
critique stage.

\paragraph{Soft Label Construction.}
Given the sampled dataset
$\mathcal{D} = \{x_i\}_{i=1}^{N}$, where $N=2000$ and $x_i$
denotes the $i$-th video, let
$\mathcal{C} = \{c_1,c_2,\ldots,c_K\}$ denote the predefined
set of $K$ emotion categories. For each video $x_i$, Qwen3-VL-4B
is prompted to assess the relevance of every emotion category and
assign an integer weight between 0 and 10. Let
$a_i^{(k)} \in \{0,1,\ldots,10\}$ denote the weight assigned to
category $c_k$. These weights represent the model's relative
assessment of the emotion categories rather than calibrated
probabilities.

We convert the predicted weights into a soft-label distribution
through normalization:
\begin{equation}
q_i^{(k)} =
\frac{a_i^{(k)}}{\sum_{j=1}^{K} a_i^{(j)}},
\label{eq:initial_soft_label}
\end{equation}
where $q_i^{(k)}$ denotes the normalized weight of category $c_k$.
Consequently, the resulting distribution
$\mathbf{q}_i=[q_i^{(1)},q_i^{(2)},\ldots,q_i^{(K)}]$
satisfies
\begin{equation}
q_i^{(k)} \geq 0,\qquad
\sum_{k=1}^{K}q_i^{(k)}=1.
\label{eq:soft_label_constraint}
\end{equation}
If all category weights are zero, the distribution cannot be
obtained through normalization; such outputs are treated as invalid
and handled by a predefined error-handling procedure.

The corresponding hard label is derived from the normalized
distribution using the maximum-weight criterion:
\begin{equation}
\hat{y}_i = c_{\arg\max_k q_i^{(k)}},
\label{eq:initial_hard_label}
\end{equation}
where $\hat{y}_i$ denotes the dominant emotion category predicted
by the initial annotator. A predefined tie-breaking rule is applied
when multiple categories share the maximum weight. The hard label
and soft-label distribution are thus derived from the same set of
model-generated category weights: the hard label identifies the
dominant category, whereas the soft-label distribution preserves
the relative weights assigned to all emotion categories.

\subsection{Critique and Risk Aggregation}
\label{sec:critique}

Although the initial soft labels generated by an MLLM provide a distribution over emotion categories, their reliability may vary across samples\cite{21}. In particular, an annotation may exhibit different types of errors: the dominant emotion may be incorrectly identified, while the overall emotion distribution may still be reasonable; conversely, the dominant category may be correct, but the relative weights assigned to different emotions may be inaccurate. Evaluating annotation reliability from only one perspective may therefore overlook important sources of uncertainty. To address this issue, we introduce a dual-dimensional critique mechanism that assesses both hard-label and soft-label risks, followed by a systematic investigation of different risk aggregation strategies, which is illustrated in Figure~\ref{fig:framework}(II).

\paragraph{Dual-dimensional critique.}
Given a video $x_i$ and its initial annotation
$\mathcal{A}_i^{(0)}=(\hat{y}_i,\mathbf{q}_i)$,
we employ two independent MLLM critics, denoted by
$\mathcal{M}_1$ and $\mathcal{M}_2$, to assess its annotation reliability. Both critics receive the original video and the initial annotation generated by the annotator. Rather than performing separate critique procedures for hard and soft labels, we incorporate the two evaluation objectives into a unified critique prompt, allowing each critic to produce both risk scores in a single inference.

Specifically, the first dimension evaluates the reliability of the dominant emotion label. Each critic examines whether the predicted hard label $\hat{y}_i$ is consistent with the visual evidence in the video and estimates the corresponding hard-label error risk. The second dimension evaluates the reliability of the complete soft-label distribution $\mathbf{q}_i$. Each critic assesses whether the relative weights assigned to different emotion categories adequately reflect the emotional evidence, focusing on potential errors in the distribution rather than merely its dominant category.

For the $j$-th critic, the two risk scores for sample $x_i$ are denoted as
\begin{equation}
r_{i,j}^{h} = \mathcal{M}_j^{h}(x_i,\hat{y}_i,\mathbf{q}_i),
\end{equation}
\begin{equation}
r_{i,j}^{s} = \mathcal{M}_j^{s}(x_i,\hat{y}_i,\mathbf{q}_i),
\end{equation}
where $r_{i,j}^{h}$ and $r_{i,j}^{s}$ represent the hard-label and soft-label risks, respectively. Both scores are constrained to the range $[0,1]$, with higher values indicating greater potential annotation errors. In our implementation, the critics provide scores with one decimal place.

As a result, each sample is associated with four risk scores:
\begin{equation}
\mathbf{R}_i =
\left[
r_{i,1}^{h},
r_{i,1}^{s},
r_{i,2}^{h},
r_{i,2}^{s}
\right].
\end{equation}
These scores provide complementary assessments from two critics and two annotation dimensions. Importantly, they are treated as relative risk estimates rather than calibrated probabilities of annotation errors.

\paragraph{Risk aggregation.}
The four risk scores provide multiple signals for identifying potentially unreliable annotations. However, different critics may exhibit different assessment capabilities, and the two critique dimensions may contribute unequally to the final risk estimation. To investigate how these factors affect sample selection, we compare four single-critic strategies and four risk aggregation strategies.

\textbf{Single-critic.}
We first consider each critic and critique dimension independently, resulting in four individual risk estimation strategies:
\begin{equation}
\begin{aligned}
S_{i}^{\mathrm{GLM-H}} &= r_{i,1}^{h}, \\
S_{i}^{\mathrm{GLM-S}} &= r_{i,1}^{s}, \\
S_{i}^{\mathrm{INT-H}} &= r_{i,2}^{h}, \\
S_{i}^{\mathrm{INT-S}} &= r_{i,2}^{s},
\end{aligned}
\end{equation}
where $\mathrm{GLM}$ and $\mathrm{INT}$ denote the GLM and InternVL critics, respectively, while $\mathrm{H}$ and $\mathrm{S}$ represent hard-label and soft-label risks. These strategies serve as individual baselines for examining the effectiveness of each critique signal.

\textbf{Multiple-critic.}
We further investigate four strategies that combine the four risk scores into a unified sample-level risk score.

\textit{(1) Mean aggregation.}
This strategy assigns equal importance to all four risk signals and computes their arithmetic mean:
\begin{equation}
S_i^{\mathrm{Mean}} =
\frac{1}{4}
\left(
r_{i,1}^{h}+r_{i,1}^{s}
+r_{i,2}^{h}+r_{i,2}^{s}
\right).
\end{equation}

\textit{(2) Maximum aggregation.}
To emphasize potentially severe annotation errors, this strategy takes the maximum among the four risk scores:
\begin{equation}
S_i^{\mathrm{Max}} =
\max
\left(
r_{i,1}^{h},r_{i,1}^{s},
r_{i,2}^{h},r_{i,2}^{s}
\right).
\end{equation}
This strategy prioritizes a sample whenever at least one critic identifies a high risk in either annotation dimension.

\textit{(3) Critic-wise maximum aggregation.}
Considering that the two critique dimensions may provide complementary evidence, we first retain the higher risk score from each critic and then average the two results:
\begin{equation}
S_i^{\mathrm{CMax}} =
\alpha \max(r_{i,1}^{h},r_{i,1}^{s})
+
\beta \max(r_{i,2}^{h},r_{i,2}^{s}),
\end{equation}
where \(\alpha, \beta \in [0,1]\) and \(\alpha + \beta = 1\).
This strategy considers the strongest risk signal identified by each critic while assigning equal importance to the two critics.

\textit{(4) Rank-based aggregation.}
Since different critics may exhibit different scoring tendencies, directly averaging their raw scores may be affected by differences in score distributions. We therefore introduce a rank-based strategy. For each of the four risk signals, all samples are independently ranked in descending order, and the normalized rank of sample $i$ is denoted by $\rho_i^{(m)}$, where $m\in\{1,2,3,4\}$. The aggregated risk score is calculated as
\begin{equation}
S_i^{\mathrm{Rank}} =
\alpha \rho_i^{(1)} + \beta \rho_i^{(2)} + \gamma \rho_i^{(3)} + \delta \rho_i^{(4)},
\end{equation}
where $\rho_i^{(m)}\in[0,1]$ is defined such that a higher value corresponds to a higher risk rank, \(\alpha, \beta, \gamma, \delta \in [0,1]\) and \(\alpha + \beta + \gamma + \delta = 1\). This strategy combines the relative ordering information from all four risk signals while reducing its dependence on their absolute score scales.

Overall, the four individual strategies and four aggregation strategies yield eight alternative risk estimation approaches. For each strategy, samples are sorted in descending order according to their corresponding risk scores. The resulting rankings are subsequently used to select samples for human review under different annotation budgets, as described in the following subsection.

\subsection{Budget-aware Human Review and Evaluation}
\label{sec:human_review}

Although the proposed dual-dimensional critique mechanism provides risk estimates for identifying potentially unreliable annotations, human verification remains essential for correcting annotation errors\cite{21}. Since manually reviewing all samples is costly and time-consuming, we introduce a budget-aware human review strategy that prioritizes samples with higher estimated risks. By allocating a limited review budget to the most suspicious samples, the proposed framework aims to maximize annotation quality improvement while minimizing human effort,which is presented in Figure~\ref{fig:framework}(III).

After obtaining risk scores for all annotated samples, we rank them in descending order of estimated error risk. Given a predefined human review budget, the top-ranked samples are selected for review and revision. During revision, human reviewers directly correct the corresponding soft-label distributions, while the remaining samples retain their initial annotations. Notably, since DFEW provides original human-annotated emotion distributions, we simulate the human review process on this dataset through \textit{Oracle Correction Simulation}, directly replacing the soft labels of selected samples with their ground-truth distributions. This simulation allows us to evaluate the effectiveness of different risk-ranking strategies in prioritizing samples for annotation correction under limited review budgets.
\section{Experiments and Results}
\label{sec:experiment}

\subsection{Implementation Details}
\label{sec:implementation}

\paragraph{Experimental environment and model deployment.}
We conduct all experiments using three locally deployed multimodal large language models (MLLMs): Qwen3-VL-4B, GLM-4.6V-Flash-9B, and InternVL3.5-8B. These models serve as the initial annotator and independent critics in our proposed framework. Specifically, Qwen3-VL-4B is employed to generate the initial soft-label annotations, while GLM-4.6V-Flash-9B and InternVL3.5-8B are used as independent critics to assess annotation reliability from both hard-label and soft-label perspectives.

\begin{table*}[t]
\centering
\resizebox{\textwidth}{!}{
\begin{tabular}{lccccc|cccc|cccc}
\toprule
\multirow{2}{*}{Method} 
& \multicolumn{5}{c|}{DFEW}
& \multicolumn{4}{c|}{FERV39K}
& \multicolumn{4}{c}{MAFW} \\
\cmidrule(lr){2-6}
\cmidrule(lr){7-10}
\cmidrule(lr){11-14}
& Acc. $\uparrow$
& Macro-F1 $\uparrow$
& JSD $\downarrow$
& P@B $\uparrow$
& R@B $\uparrow$
& Acc. $\uparrow$
& Macro-F1 $\uparrow$
& P@B $\uparrow$
& R@B $\uparrow$
& Acc. $\uparrow$
& Macro-F1 $\uparrow$
& P@B $\uparrow$
& R@B $\uparrow$ \\
\midrule

\multicolumn{14}{l}{\textit{Initial Annotation}} \\
Qwen3-VL-4B
& 0.5955 & 0.4956 & 0.4313 & -- & --
& 0.3926 & 0.2778 & -- & --
& 0.4335 & 0.2815 & -- & -- \\

\midrule
\multicolumn{14}{l}{\textit{Single-Critic}} \\
GLM-H
& \textbf{0.7003} & 0.6361 & \underline{0.3365} & \textbf{0.5240} & \textbf{0.2591}
& \textbf{0.5274} & \textbf{0.4963} & \textbf{0.6741} & \textbf{0.2220}
& \textbf{0.5659} & \textbf{0.4670} & \textbf{0.6619} & \textbf{0.2336} \\
GLM-S
& 0.6906 & 0.6257 & 0.3392 & 0.4755 & 0.2351
& \underline{0.5217} & \underline{0.4926} & \underline{0.6453} & \underline{0.2125}
& 0.5532 & \underline{0.4610} & 0.5987 & 0.2113 \\
InternVL-H
& 0.6882 & 0.6239 & 0.3420 & 0.4635 & 0.2292
& 0.4992 & 0.4631 & 0.5328 & 0.1754
& 0.5430 & 0.4506 & 0.5474 & 0.1932 \\
InternVL-S
& 0.6796 & 0.6122 & 0.3462 & 0.4204 & 0.2079
& 0.4971 & 0.4588 & 0.5224 & 0.1720
& 0.5280 & 0.4293 & 0.4727 & 0.1669 \\

\midrule
\multicolumn{14}{l}{\textit{Multiple-Critic}} \\
Mean
& 0.6957 & \underline{0.6362} & 0.3387 & 0.5008 & 0.2476
& 0.5101 & 0.4682 & 0.5871 & 0.1933
& 0.5500 & 0.4501 & 0.5829 & 0.2057 \\
Max
& 0.6857 & 0.6191 & 0.3423 & 0.4511 & 0.2230
& 0.5043 & 0.4615 & 0.5585 & 0.1839
& 0.5395 & 0.4456 & 0.5300 & 0.1871 \\
Critic-wise Max
& 0.6904 & 0.6301 & 0.3398 & 0.4743 & 0.2345
& 0.5154 & 0.4736 & 0.6140 & 0.2022
& 0.5555 & 0.4561 & 0.6101 & 0.2154 \\
Rank-based
& \underline{0.6986} & \textbf{0.6379} & \textbf{0.3361} & \underline{0.5153} & \underline{0.2548}
& 0.5159 & 0.4743 & 0.6164 & 0.2030
& \underline{0.5607} & 0.4591 & \underline{0.6363} & \underline{0.2246} \\

\bottomrule
\end{tabular}
}
\caption{Main experimental results on three DFER datasets, including DFEW, FERV39K, and MAFW. We evaluate annotation quality and budget-aware review performance using five metrics on DFEW (Accuracy, Macro-F1, JSD, Precision@B, and Recall@B), and four metrics on FERV39K and MAFW (Accuracy, Macro-F1, Precision@B, and Recall@B), as human-annotated emotion distributions required for JSD are only available on DFEW. The human review budget is fixed at 20\% of the samples for all datasets, with $B$ denoting the number of selected samples for review. Higher values indicate better performance for all metrics except JSD, where lower values indicate better agreement with human-annotated emotion distributions.}
\label{tab:main_results}
\end{table*}

Regarding the computational environment, Qwen3-VL-4B and InternVL3.5-8B are deployed on an NVIDIA A800 GPU with 80 GB of memory, whereas GLM-4.6V-Flash-9B is deployed on two NVIDIA GeForce RTX 2080 Ti GPUs with 44 GB of memory in all. All three models are executed locally, enabling independent inference and annotation evaluation without relying on external model APIs.

\paragraph{Datasets.}
We conduct experiments on three widely used DFER datasets: DFEW\cite{9}, FERV39K\cite{10}, and MAFW\cite{11}. DFEW contains 16,372 video clips collected from movies, covering seven basic emotion categories and providing both categorical labels and human-annotated emotion distribution vectors. FERV39K consists of 38,935 video clips across seven basic emotions, covering four major scenarios and 22 scenes. MAFW contains 10,045 video clips collected from movies, television dramas, and short videos, with annotations covering 11 basic and 32 compound emotion categories. Together, these datasets provide diverse facial expression samples and annotation characteristics for evaluating the proposed framework.

\paragraph{Evaluation Metrics.}
We employ five metrics to evaluate annotation quality and risk-based sample selection: Accuracy, Macro-F1, Jensen-Shannon Divergence (JSD), Precision@B, and Recall@B. Accuracy measures the proportion of correctly annotated samples, while Macro-F1 calculates the average F1-score across emotion categories to account for class imbalance. JSD quantifies the divergence between model-generated and human-annotated emotion distributions, providing a measure of soft-label quality. JSD is only evaluated on DFEW, where human-annotated emotion distributions are available. To assess the effectiveness of risk-based sample prioritization, Precision@B measures the proportion of erroneous annotations among the top-$B$ highest-risk samples, whereas Recall@B measures the proportion of all erroneous annotations captured within this selected subset. Higher Accuracy, Macro-F1, Precision@B, and Recall@B indicate better performance, while lower JSD indicates closer alignment with human annotations.

\subsection{Main Results}
\label{sec:results}

We evaluate our methods on DFEW, FERV39K, and MAFW, with experimental results presented in Table~\ref{tab:main_results}. Overall, critic-guided human review consistently improves the quality of initial annotations across all three datasets. Among the single-critic strategies, GLM-H achieves the strongest overall performance, improving Accuracy by 17.6\%, 34.3\%, and 30.5\% on DFEW, FERV39K, and MAFW, respectively, compared with the initial annotations. Macro-F1 also increases substantially, with relative gains of 28.4\%, 78.1\%, and 66.6\%, respectively. On DFEW, GLM-H further reduces JSD by 22.0\%, indicating improved alignment with human emotion distributions. In addition, hard-label risk consistently outperforms soft-label risk for both critics, suggesting that hard-label uncertainty provides a more effective signal for identifying samples requiring review. Regarding risk aggregation, Rank-based achieves the best overall performance among the aggregation strategies on DFEW and MAFW, while Critic-wise Max performs best on FERV39K in terms of Accuracy and Recall@B. Nevertheless, aggregation does not consistently surpass the strongest individual critic, particularly GLM-H. This suggests that combining multiple critics does not necessarily improve risk estimation, as less reliable signals may introduce noise and weaken the contribution of stronger critics.

\section{Analysis and Discussion}
\label{sec:analysis}

\begin{table}[t]
\centering
\resizebox{\columnwidth}{!}{
\begin{tabular}{lccccc}
\toprule
Method
& Acc. $\uparrow$
& Macro-F1 $\uparrow$
& JSD $\downarrow$
& P@B $\uparrow$
& R@B $\uparrow$ \\
\midrule
Random
& 0.6753 & 0.6058 & 0.3449 & 0.3989 & 0.1972 \\
GLM-H
& \textbf{0.7003} & \textbf{0.6361} & \textbf{0.3365} & \textbf{0.5240} & \textbf{0.2591} \\
\bottomrule
\end{tabular}
}
\caption{Comparison between the best risk aggregation strategy and random selection on DFEW under the same human review budget.The human review budget is set to 20\%.}
\label{tab:dual_critique_analysis}
\end{table}

\paragraph{Critique Mechanism Analysis.}
To verify the effectiveness of the proposed critique mechanism, we compare GLM-H with random sample selection under the same human review budget on DFEW, as shown in Table~\ref{tab:dual_critique_analysis}. The results show that critique-guided selection consistently outperforms random selection across all five metrics, yielding relative improvements of 3.7\% in Accuracy, 5.0\% in Macro-F1, 31.4\% in Precision@B, and 31.3\% in Recall@B, while reducing JSD by 2.4\%. In particular, the substantial gains in Precision@B and Recall@B demonstrate that risk-based selection is more effective at identifying potentially erroneous annotations within a limited review budget. These results validate the effectiveness of the proposed critique-guided review mechanism and highlight its advantage over random selection.

\begin{table}[t]
\centering
\small
\setlength{\tabcolsep}{5pt}
\begin{tabular}{cccc}
\toprule
Budget & Accuracy $\uparrow$ & Macro-F1 $\uparrow$ & JSD $\downarrow$ \\
\midrule
0.00 & 0.5955 & 0.4956 & 0.4313 \\
0.05 & 0.6223 & 0.5315 & 0.4074 \\
0.10 & 0.6469 & 0.5672 & 0.3840 \\
0.15 & 0.6734 & 0.6055 & 0.3603 \\
0.20 & 0.7003 & 0.6361 & 0.3365 \\
0.25 & 0.7264 & 0.6676 & 0.3129 \\
0.30 & 0.7501 & 0.6968 & 0.2900 \\
0.40 & 0.7976 & 0.7567 & 0.2455 \\
0.50 & 0.8392 & 0.8107 & 0.2010 \\
0.60 & 0.8750 & 0.8556 & 0.1582 \\
0.70 & 0.9104 & 0.8972 & 0.1164 \\
0.80 & 0.9439 & 0.9342 & 0.0751 \\
0.90 & 0.9771 & 0.9709 & 0.0337 \\
1.00 & 1.0000 & 1.0000 & 0.0000 \\
\bottomrule
\end{tabular}
\caption{Performance of GLM-H under different human review budgets on DFEW.}
\label{tab:budget_analysis}
\end{table}

\paragraph{Budget Analysis.}
We investigate the impact of different human review budgets on annotation quality using GLM-H on DFEW, as illustrated in Table~\ref{tab:budget_analysis}. As the review budget increases, Accuracy and Macro-F1 consistently improve, while JSD decreases, demonstrating the effectiveness of risk-based sample prioritization. Notably, with only 30\% of the samples reviewed, Accuracy and Macro-F1 achieve relative improvements of 26.0\% and 40.6\% over the initial annotations, respectively, accompanied by a 32.7\% reduction in JSD. When the budget reaches 50\%, the improvements further increase to 40.9\% and 63.6\% in Accuracy and Macro-F1, respectively, while JSD is reduced by 53.4\%. These results indicate that the proposed method can substantially enhance annotation quality under limited human review budgets, with further review progressively bringing the annotations closer to the fully corrected results.

\begin{figure}[t]
    \centering
    \includegraphics[width=\columnwidth]
    {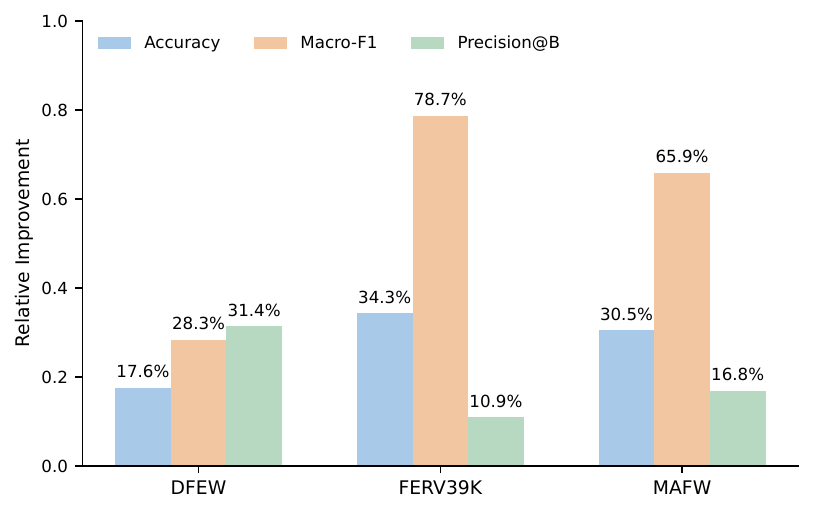}
    \caption{Relative improvements in Accuracy and Macro-F1 over initial annotations, and Precision@B over random selection, achieved by GLM-H across three datasets.}
    \label{fig:cross_dataset_improvement}
\end{figure}

\paragraph{Cross-Dataset Analysis.}
We also explore the cross-dataset performance of GLM-H in terms of annotation quality improvement and risk screening effectiveness, as presented in Figure~\ref{fig:cross_dataset_improvement}. Overall, GLM-H achieves consistent improvements across all three datasets. In particular, Macro-F1 exhibits substantial relative gains of 28.3\%, 78.7\%, and 65.9\% on DFEW, FERV39K, and MAFW, respectively, while Accuracy improves by 17.6\%, 34.3\%, and 30.5\%. These results demonstrate the effectiveness of the proposed method across datasets with different characteristics. Regarding risk screening, Precision@B improves over random selection by 31.4\%, 10.9\%, and 16.8\%, respectively. Although the magnitude of improvement varies across datasets, the consistent gains indicate that GLM-H can effectively prioritize potentially erroneous annotations under different data distributions, highlighting its cross-dataset applicability.

\begin{table}[t]
    \centering
    \small
    \setlength{\tabcolsep}{10pt}
    \begin{tabular}{lccc}
        \toprule
        \textbf{Training Strategy} & \textbf{UAR} & \textbf{WAR} & \textbf{KL Divergence} \\
        \midrule
        Hard-label Training & 53.23 & 65.27 & 0.80 \\
        Soft-label Training & 53.45 & 66.32 & 0.66 \\
        Improvement (\%) & 0.4 & 1.6 & 17.5 \\
        \bottomrule
    \end{tabular}
    \caption{Comparison between hard-label and soft-label training based on the Former-DFER architecture. UAR and WAR measure classification performance, while KL Divergence evaluates the discrepancy between predicted and target label distributions.}
    \label{tab:former_soft_hard_comparison}
\end{table}

\paragraph{Soft-label Training Analysis}

To further investigate the effectiveness of soft-label supervision in DFER, we conduct a comparative experiment using Former-DFER\cite{33} as the backbone architecture, with hard-label training and soft-label training as two different supervision strategies. We evaluate their performance using three metrics: Unweighted Average Recall (UAR), Weighted Average Recall (WAR), and Kullback--Leibler (KL) Divergence. Specifically, UAR calculates the average recall across all emotion categories, treating each category equally, while WAR computes the overall recall weighted by the number of samples in each category. KL Divergence measures the discrepancy between the predicted emotion distributions and the corresponding target distributions, where lower values indicate better distributional alignment.

As shown in Table~\ref{tab:former_soft_hard_comparison}, soft-label training consistently outperforms hard-label training across all three metrics. In terms of classification performance, UAR increases from 53.23\% to 53.45\%, corresponding to a relative improvement of 0.4\%, while WAR improves from 65.27\% to 66.32\%, yielding a 1.6\% relative gain. Although the improvements in classification metrics are relatively modest, they indicate that soft-label supervision can provide additional learning signals beyond conventional hard labels. More importantly, KL Divergence decreases from 0.80 to 0.66, representing a substantial reduction of 17.5\%. This result suggests that soft-label training enables the model to better capture the underlying emotion distributions and learn more informative representations of emotional ambiguity. Overall, these findings provide empirical evidence for the benefits of soft-label supervision in DFER, particularly in modeling the distributional characteristics of ambiguous facial expressions.
\section{Conclusion}

In this paper, we propose RACR, a risk-aware critique and revision framework for soft-label annotation in DFER. RACR leverages MLLMs to generate initial emotion distributions, perform dual-dimensional critiques of hard-label and soft-label errors, and prioritize unreliable samples for budget-aware human revision. Extensive experiments on DFEW, FERV39K, and MAFW demonstrate its effectiveness in improving annotation quality and identifying potentially erroneous samples across diverse datasets. We also investigate multiple risk aggregation methods and analyze the effectiveness of hard-label and soft-label risks in identifying annotation errors. Our work can provide a valuable foundation for future soft-label-based DFER research.

\section*{LLM Usage Statement}

Large language models (LLMs) were used as auxiliary tools throughout this research. For methodology development, we consulted relevant literature and discussed potential experimental designs with LLMs to help formulate the final methodology. During experimentation, LLMs assisted in generating and refining code scripts. For manuscript preparation, LLMs were used to improve language clarity and readability. All research decisions, experimental procedures, result analyses, and final manuscript contents were reviewed and verified by the authors, who take full responsibility for the work.

{
    \small
    \bibliographystyle{ieeenat_fullname}
    \bibliography{main}
}

\clearpage
\setcounter{page}{1}
\maketitlesupplementary

\section{More Information about Datasets}
\label{sec:datasets}

\subsection{DFEW}

The Dynamic Facial Expression in-the-Wild (DFEW) dataset is a large-scale benchmark for dynamic
facial expression recognition under unconstrained real-world
conditions. It contains 16,372 video clips collected from more
than 1,500 movies, covering diverse facial expression patterns
and challenging environmental conditions, such as variations
in illumination, head pose, and facial occlusion. Each video
clip was independently annotated multiple times by human
annotators, providing both a single categorical label and a
seven-dimensional emotion distribution vector. The dataset
covers seven basic emotion categories: happiness, sadness,
neutrality, anger, surprise, disgust, and fear. The distribution
annotations make DFEW particularly suitable for evaluating
the quality of model-generated soft labels.

For conventional DFER classification benchmarks, DFEW
provides a predefined five-fold cross-validation protocol.
The commonly used single-label benchmark consists of 11,697
video clips selected from the complete dataset. In each fold,
four subsets are used for training and the remaining subset
for testing, and the final performance is typically reported
as the average across the five folds. Therefore, DFEW follows
a five-fold cross-validation protocol rather than a single
fixed training-validation split.

\subsection{FERV39K}

FERV39K is a large-scale, multi-scene
dataset designed to evaluate facial expression recognition
in diverse real-world scenarios. It consists of 38,935 video
clips collected from four major scenarios, which are further
divided into 22 fine-grained scenes. These scenarios include
daily life, entertainment, interviews, and other social
contexts, providing substantial variations in facial
expressions and environmental conditions. Each clip is
annotated with one of seven basic emotion categories:
happiness, sadness, neutrality, anger, surprise, disgust, and
fear. To improve annotation reliability, the dataset adopts
a professional human annotation process involving multiple
annotators.

Unlike DFEW, FERV39K adopts an official training-testing
split instead of a five-fold cross-validation protocol.
Specifically, 31,088 clips are assigned to the training set,
while the remaining 7,847 clips constitute the test set,
corresponding to an approximately 80\%/20\% partition.
The original benchmark does not specify a separate fixed
validation set as part of this official split. Researchers may
further construct a validation subset from the training data
when required by their experimental settings.

\subsection{MAFW}

MAFW is a large-scale, multi-modal and
compound affective database for dynamic facial expression
recognition in the wild. It contains 10,045 video-audio clips
collected from movies, television dramas, and short videos
across different countries and cultural backgrounds. In
addition to visual and audio information, MAFW provides
bilingual emotional descriptive texts, offering richer
annotations for understanding complex affective behaviors.
Each clip was independently annotated by 11 trained
annotators, and an expectation-maximization-based reliability
estimation procedure was employed to improve annotation
quality.

A distinctive characteristic of MAFW is its support for both
single and compound emotion recognition. The single-expression
set contains 9,172 clips annotated with 11 individual emotion
categories, including anger, disgust, fear, happiness, sadness,
surprise, contempt, anxiety, helplessness, disappointment,
and neutrality. In addition, the multiple-expression set
contains 4,058 clips covering 32 compound emotion categories,
where multiple emotions can co-occur within the same video.
Accordingly, the original MAFW benchmarks include both
11-class single-expression recognition and 43-class compound
expression recognition, with the latter combining the 11
single-expression categories and 32 compound categories.

For its benchmark evaluations, MAFW adopts a five-fold
cross-validation protocol. The five folds are used to
alternately construct training and testing subsets, and
the average performance across the folds is reported.
This protocol is commonly followed in both single-expression
and compound-expression recognition experiments.

\section{Further Details of Experiments}
\label{sec:details}

\subsection{Deployed MLLMs}
\label{sec:deployed_mllms}

\begin{figure*}[t]
    \centering
    \includegraphics[width=0.95\textwidth]{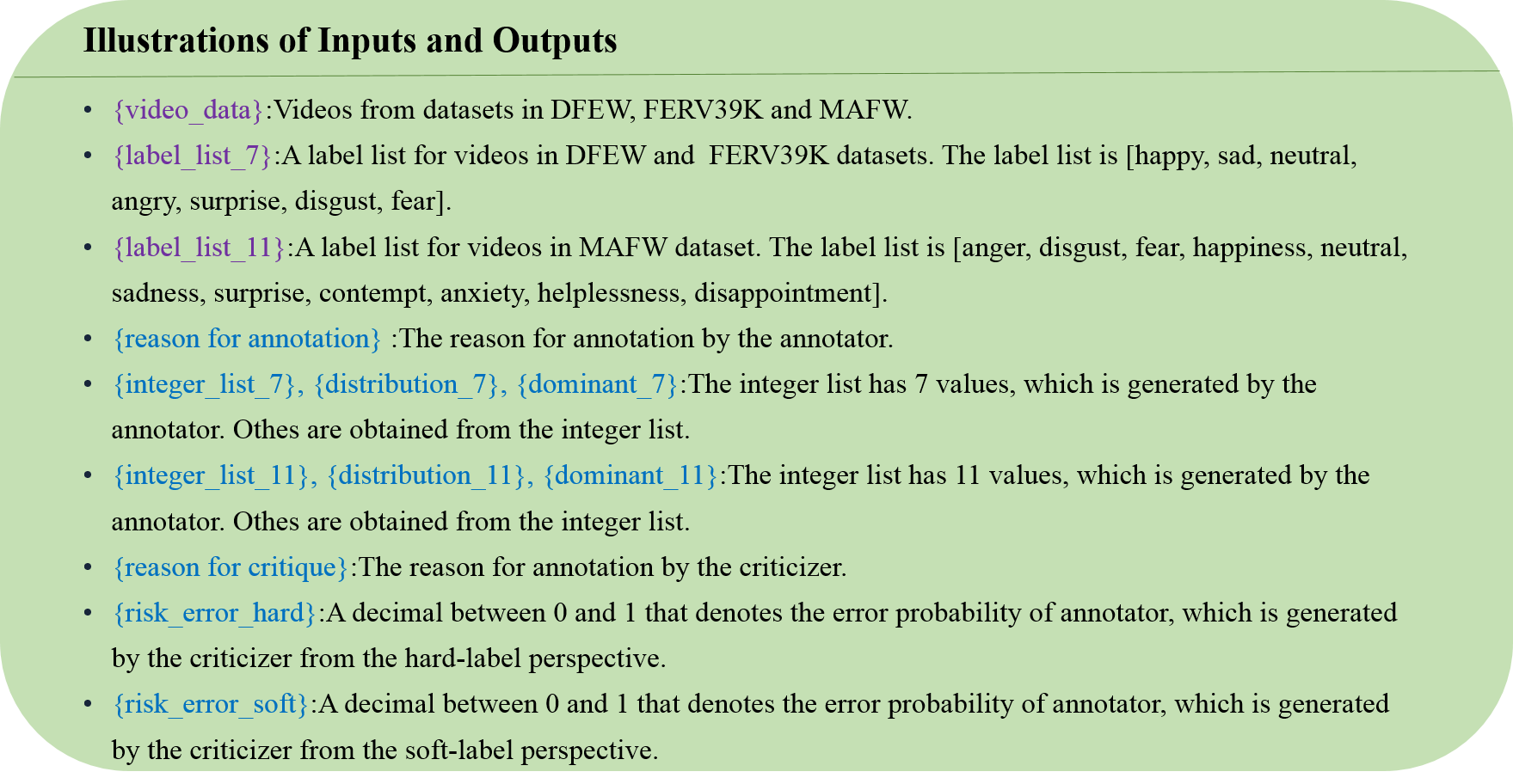}
    \caption{Illustrations of Inputs and Outputs.}
    \label{fig:illustration}
\end{figure*}

\begin{figure*}[t]
    \centering
    \includegraphics[width=0.95\textwidth]{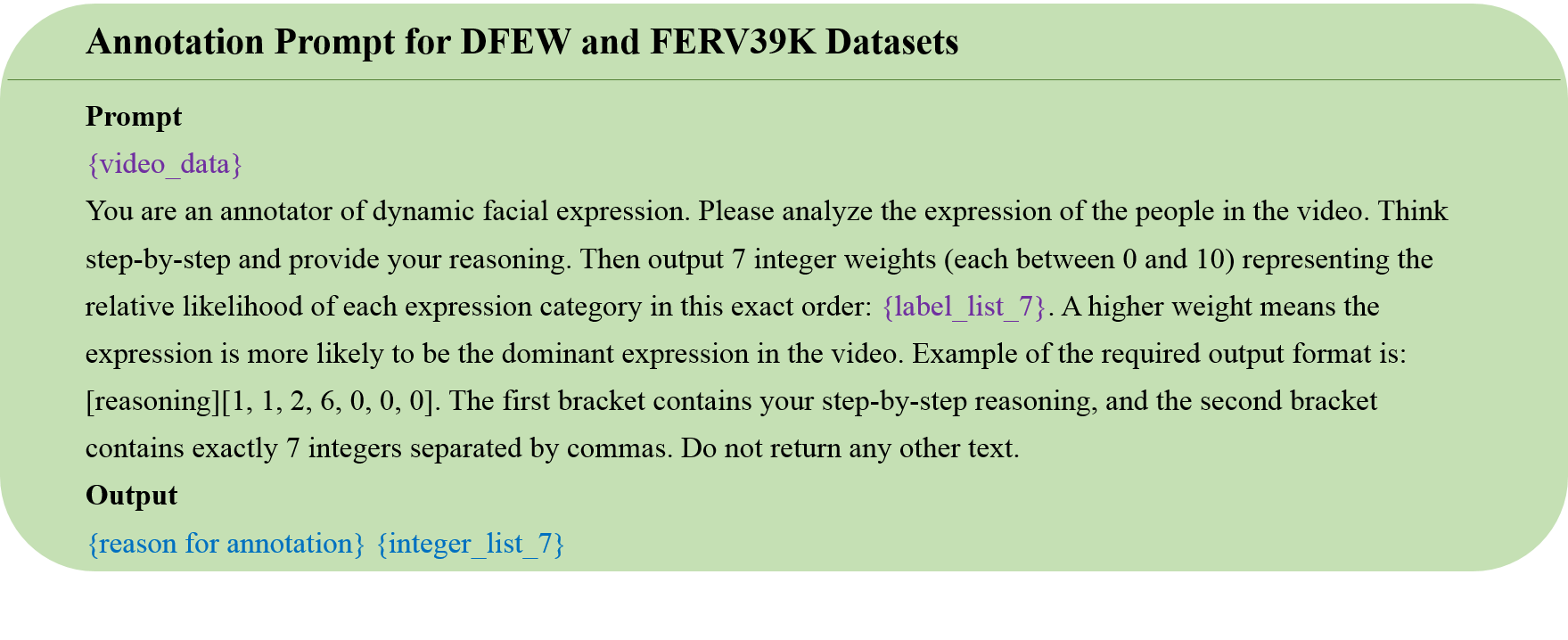}
    \caption{Annotation Prompt for DFEW and FERV39K Datasets
.}
    \label{fig:annotation_prompt_1}
\end{figure*}

\begin{figure*}[t]
    \centering
    \includegraphics[width=0.95\textwidth]{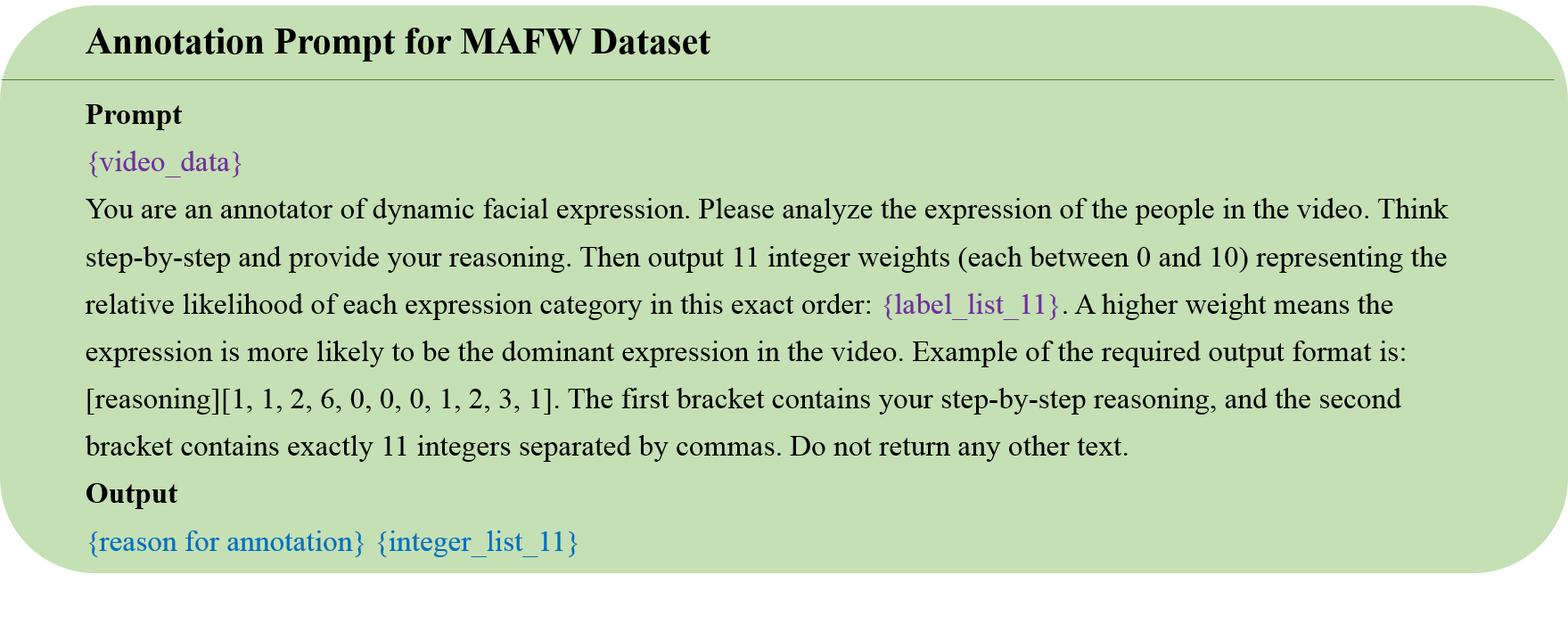}
    \caption{Annotation Prompt for MAFW Dataset
.}
    \label{fig:annotation_prompt_2}
\end{figure*}

\begin{figure*}[t]
    \centering
    \includegraphics[width=0.95\textwidth]{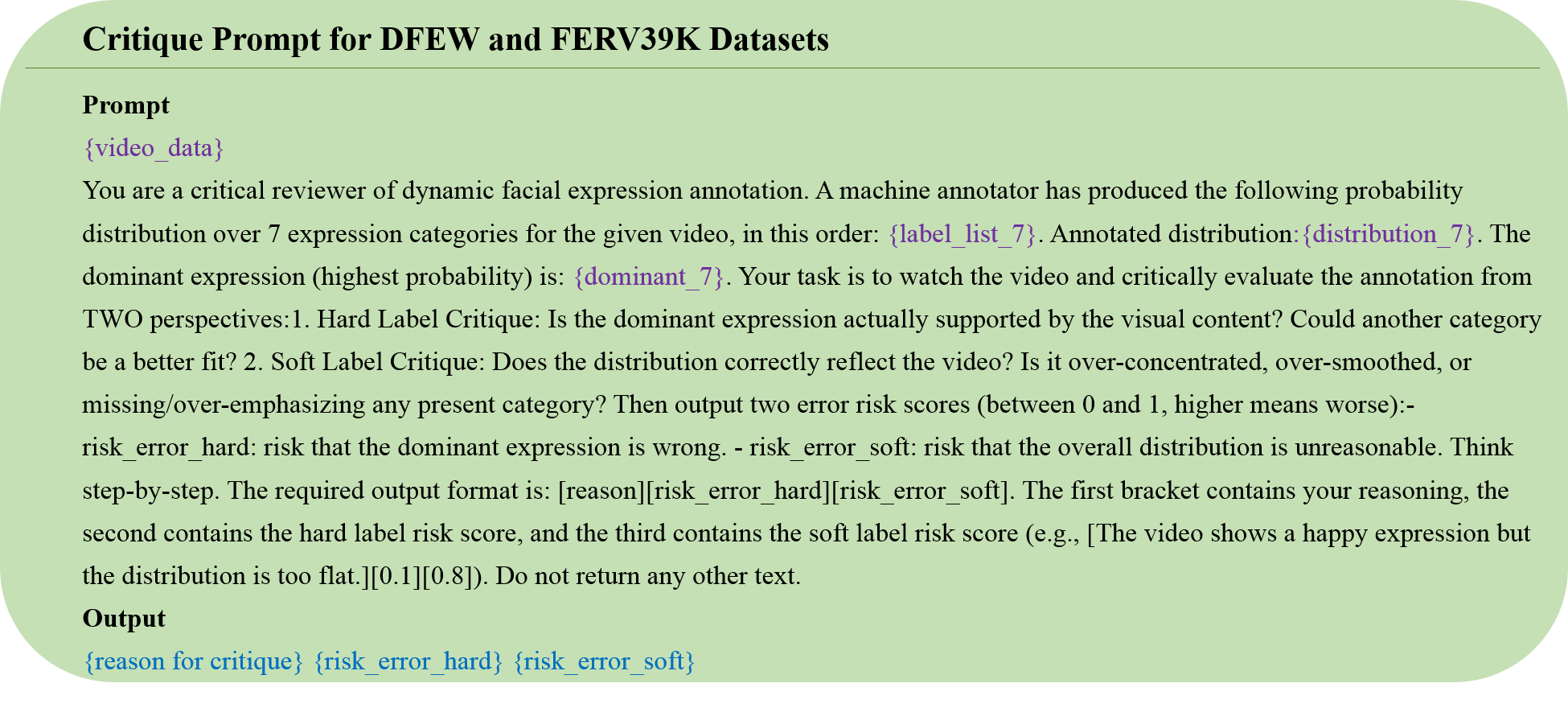}
    \caption{Critique Prompt for DFEW and FERV39K Datasets
.}
    \label{fig:critique_prompt_1}
\end{figure*}

\begin{figure*}[t]
    \centering
    \includegraphics[width=0.95\textwidth]{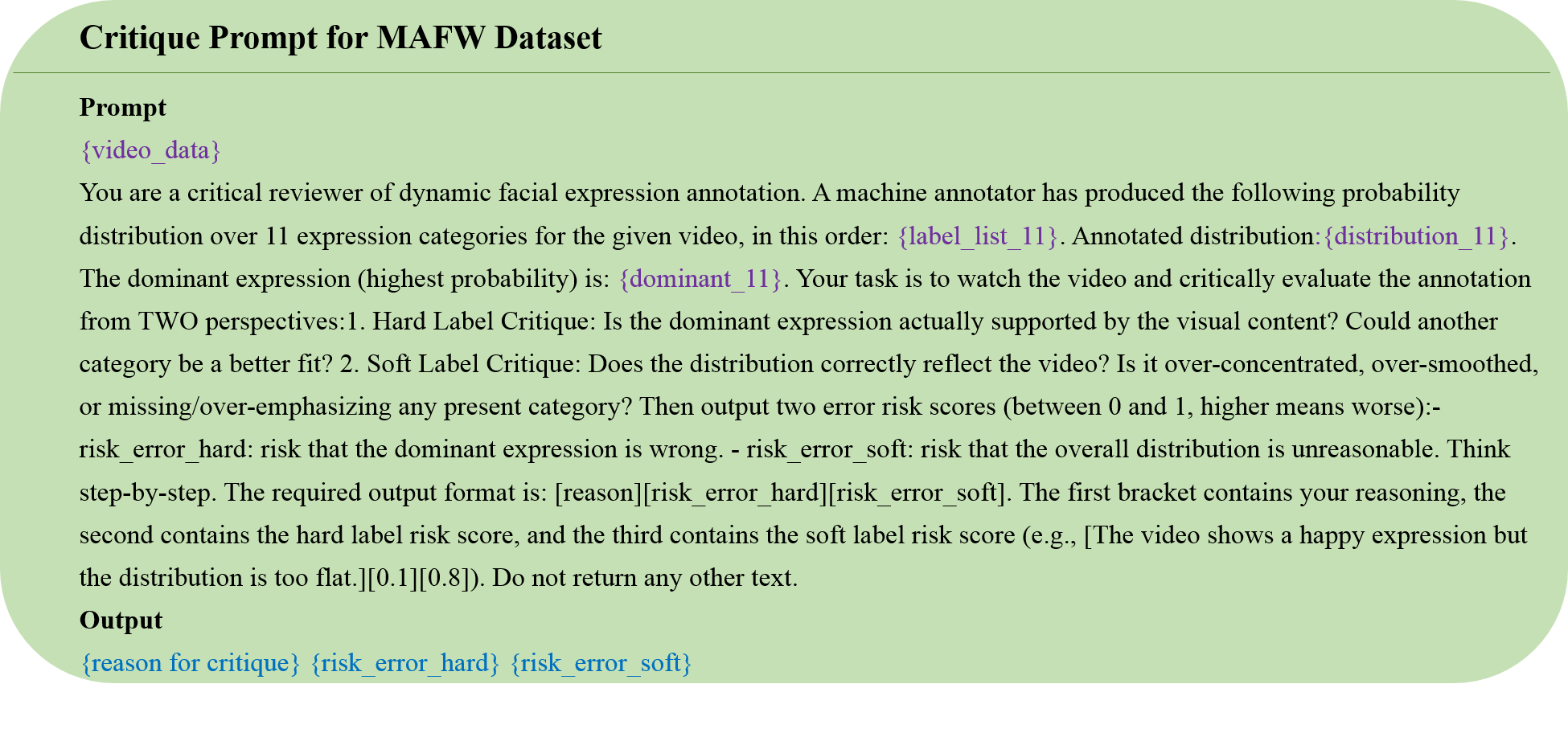}
    \caption{Critique Prompt for MAFW Dataset
.}
    \label{fig:critique_prompt_2}
\end{figure*}

We deploy three open-source MLLMs in our experiments, including Qwen3-VL-4B
, InternVL3.5-8B
, and GLM-4.6V-Flash-9B
. These models are selected to provide
diverse multi-modal understanding and reasoning capabilities
for initial soft-label generation and subsequent annotation
critique. All three models support visual-language interaction,
enabling them to analyze facial expression information from
video inputs and generate structured responses according to
our predefined prompts.

\textbf{Qwen3-VL-4B.}
Qwen3-VL-4B is a compact vision-language model developed by
the Qwen team. It adopts a unified multi-modal architecture
that integrates a vision encoder, a vision-language merger,
and a large language model backbone. The model is designed
to support comprehensive visual perception, multi-modal
reasoning, and video understanding. In particular, its
enhanced temporal modeling and visual-text alignment
capabilities make it suitable for analyzing dynamic visual
content. In our framework, Qwen3-VL-4B serves as the initial
soft-label annotator, generating emotion distribution scores
for each video clip. It is deployed on a single NVIDIA A800
GPU with 80 GB of memory.

\textbf{InternVL3.5-8B.}
InternVL3.5-8B is an open-source MLLM developed by the
OpenGVLab team. It follows a Vision Transformer--MLP--LLM
architecture, combining an InternViT-based vision encoder
with a Qwen3-based language backbone. The model incorporates
dynamic high-resolution processing to enhance visual
perception and supports multi-modal reasoning across diverse
visual understanding tasks. These capabilities make it
suitable for examining facial expression cues and evaluating
the consistency of generated emotion distributions. In RACR,
InternVL3.5-8B acts as one of the two independent critics,
assessing potential annotation errors from both hard-label
and soft-label perspectives. It is deployed on a single
NVIDIA A800 GPU with 80 GB of memory.

\textbf{GLM-4.6V-Flash-9B.}
GLM-4.6V-Flash-9B is a lightweight multi-modal model from
the GLM-4.6V family, developed by Zhipu AI. With
approximately 9 billion parameters, it is designed for
local deployment and low-latency multi-modal applications.
The model supports visual understanding and multi-modal
reasoning, together with a long-context capability of up
to 128K tokens. Its relatively compact model size provides
a practical option for local inference under limited
computational resources. In our framework, GLM-4.6V-Flash-9B
serves as the second independent critic, providing
complementary assessments of hard-label and soft-label
annotation risks. It is deployed across two NVIDIA GeForce
RTX 2080 Ti GPUs, each equipped with 22 GB of memory.

Overall, the three MLLMs play complementary roles in RACR:
Qwen3-VL-4B generates the initial soft labels, while
InternVL3.5-8B and GLM-4.6V-Flash-9B independently critique
the generated annotations. All models are locally deployed
and used under the same prompt-based annotation and critique
protocol, ensuring consistent interactions across the three
datasets.

\subsection{Examples of Prompt Strategies}

To ensure consistent and structured interactions with MLLMs, we design two dedicated prompt
strategies for RACR: an initial soft-label annotation prompt and
a dual-dimensional critique prompt. The former guides the
annotator to analyze facial expressions in an input video and
generate emotion distribution scores, while the latter instructs
the critics to assess potential annotation errors from both
hard-label and soft-label perspectives and produce corresponding
risk scores.

Importantly, the same two prompt templates are consistently
applied to all three datasets, including DFEW, FERV39K, and
MAFW. This
design ensures that the annotation and critique procedures
remain consistent across different data sources, allowing us
to evaluate the general applicability of the proposed framework
under a unified prompting strategy.

For clarity, we provide representative examples of the two
prompt strategies in this section. As is illustrated in Figure~\ref{fig:illustration},
purple text denotes the input instructions or information
provided to the MLLMs, whereas blue text denotes the expected
output fields and response format. The annotation prompt
specifies the emotion categories, scoring range, and output
requirements, which is presented in Figure~\ref{fig:annotation_prompt_1} and Figure~\ref{fig:annotation_prompt_2}, encouraging the annotator to generate structured
emotion scores for subsequent normalization into soft-label
distributions. The critique prompt defines the evaluation
criteria for hard-label correctness and soft-label distribution
quality, which is shown in Figure~\ref{fig:critique_prompt_1} and Figure~\ref{fig:critique_prompt_2}, requiring each critic to return the corresponding
risk scores in a predefined format.

It is worth noting that the annotation and critique prompts
for the three datasets share the same fundamental design,
including the task instructions, evaluation criteria, scoring
rules, and output formats. The only modification concerns
the emotion category definitions. Specifically, DFEW and
FERV39K contain seven basic emotion categories, whereas
MAFW uses eleven single-expression categories in our
experiments. Therefore, we adjust the corresponding emotion
category list in the MAFW prompts to match its annotation
scheme, while keeping all other prompt components unchanged.
This design maintains a consistent annotation and critique
protocol across datasets while accommodating their
different emotion category settings.

The annotation prompts instruct the MLLMs to analyze the
input video and assign scores to the specified emotion
categories, which are subsequently normalized into
soft-label distributions. The critique prompts provide the
initial annotations as input and guide the critic models
to assess potential errors from two complementary
perspectives: hard-label correctness and soft-label
distribution quality. Both types of prompts specify
structured output requirements to facilitate automatic
result parsing and subsequent risk-based sample selection.

During our experiments, the deployed MLLMs demonstrate
strong adherence to the designed prompt instructions. They
consistently follow the specified scoring requirements and
output formats, producing structured annotation and critique
results across all three datasets. This observation supports
the practical feasibility of our prompt-based interaction
design and provides a consistent basis for the subsequent
risk estimation and budget-aware sample selection procedures.

\subsection{Inference Settings}
\label{app:inference_settings}

To ensure consistent and efficient inference across different
MLLMs, we configure the video input and generation parameters
according to the requirements of each model. As is presented in Table~\ref{tab:inference_settings},
Qwen3-VL-4B directly takes the complete video as input, with
the maximum pixel setting configured to $128 \times 28 \times 28$
and the number of sampled frames set to 8. In contrast,
GLM-4.6V-Flash-9B and InternVL3.5-8B receive pre-extracted
video frame sequences as visual inputs. For GLM-4.6V-Flash-9B,
we uniformly sample 4 frames from each video and resize them
to $224 \times 224$. For InternVL3.5-8B, 4 frames are
similarly sampled, with each frame resized to $448 \times 448$.
For all three models, the maximum number of generated tokens
is set to 256 to constrain the response length and maintain
consistent output requirements.

\begin{table}[h]
    \centering
    \scriptsize
    \setlength{\tabcolsep}{4pt}
    \renewcommand{\arraystretch}{1.1}
    \begin{tabular}{lcccc}
        \toprule
        \textbf{Model} & \textbf{Input} & \textbf{Frames} & \textbf{Resolution} & \textbf{Tokens} \\
        \midrule
        Qwen3-VL-4B & Video & 8 & $128 \times 28 \times 28$ & 256 \\
        GLM-4.6V-Flash & Frames & 4 & $224 \times 224$ & 256 \\
        InternVL3.5-8B & Frames & 4 & $448 \times 448$ & 256 \\
        \bottomrule
    \end{tabular}
    \caption{Inference configurations of the three deployed MLLMs.}
    \label{tab:inference_settings}
\end{table}

These configurations are adopted for the vast majority of
annotation and critique tasks in our experiments. However,
a small number of video samples may encounter inference
failures during initial annotation or subsequent critique.
For these cases, we make minor adjustments to the corresponding
input or inference settings and rerun the affected tasks to
obtain valid outputs. Such adjustments are applied only when
necessary, while the configurations described above remain
the standard settings for the overall experimental procedure.

\section{Extended Discussions and Experiments}
\label{sec:extended_discussion}

\subsection{Analyses of Reasoning in Annotation}
\label{app:analyses_reasoning}

\begin{table}[t]
    \centering
    \small
    \setlength{\tabcolsep}{8pt}
    \begin{tabular}{lccc}
        \toprule
        \textbf{Setting} & \textbf{Accuracy} $\uparrow$ & \textbf{Macro-F1} $\uparrow$ & \textbf{JSD} $\downarrow$\\
        \midrule
        w/o Reasoning & 0.5407 & 0.4341 & 0.4343 \\
        w/ Reasoning & \textbf{0.6018} & \textbf{0.5000} & \textbf{0.4333} \\
        \midrule
        Improvement (\%) & +11.3\% & +15.2\% & +0.23\% \\
        \bottomrule
    \end{tabular}
    \caption{Effect of explicit reasoning requirements on the initial soft-label annotation performance of Qwen3-VL-4B on DFEW.}
    \label{tab:reasoning_annotation}
\end{table}

To investigate the influence of explicit reasoning requirements
on MLLM-based annotation, we conduct a comparative experiment
using Qwen3-VL-4B on the 2,000 previously sampled DFEW videos.
Specifically, we evaluate two prompting settings: one explicitly
requires the model to generate its reasoning process before
producing the final emotion scores, while the other directly
requests the annotation results without requiring an explicit
reasoning process. All other experimental settings are kept
consistent to isolate the effect of the reasoning requirement.

As shown in Table~\ref{tab:reasoning_annotation}, explicitly
requiring reasoning leads to consistent improvements across
all three evaluation metrics. In terms of categorical
annotation quality, Accuracy increases from 0.5407 to 0.6018,
representing a relative improvement of 11.3\%, while Macro-F1
increases from 0.4341 to 0.5000, corresponding to a 15.2\%
improvement. These results suggest that explicitly prompting
the model to reason about facial expression cues before
assigning emotion scores can improve its ability to identify
the dominant emotion category and achieve more balanced
recognition across different emotion classes.

Regarding soft-label quality, JSD decreases slightly from
0.4343 to 0.4333, corresponding to a relative reduction of
0.23\%. Although the improvement is relatively marginal,
it indicates that explicit reasoning does not compromise
the alignment between model-generated emotion distributions
and human annotations. The substantially larger gains in
Accuracy and Macro-F1 compared with the marginal JSD
reduction further suggest that explicit reasoning primarily
benefits categorical annotation decisions, while its effect
on the overall emotion distribution remains limited.

Overall, these findings demonstrate the practical value of
including explicit reasoning requirements in the initial
soft-label annotation prompt. Therefore, we retain the
reasoning-enabled prompting strategy in RACR for subsequent
annotation experiments.

\begin{table*}[t]
    \centering
    \small
    \setlength{\tabcolsep}{12pt}
    \renewcommand{\arraystretch}{1.2}
    \begin{tabular}{lccccc}
        \toprule
        \textbf{Setting} &
        \textbf{Acc} $\uparrow$&
        \textbf{Macro-F1} $\uparrow$&
        \textbf{JSD} $\downarrow$&
        \textbf{P@B} $\uparrow$&
        \textbf{R@B} $\uparrow$\\
        \midrule
        \multicolumn{6}{l}{\textit{Initial Annotation}} \\
        InternVL3.5-8B
        & 0.5057 & 0.4001 & 0.4842 & -- & -- \\
        \midrule
        \multicolumn{6}{l}{\textit{With Reasoning}} \\
        GLM-H
        & 0.6454 & \underline{0.6068} & 0.3786 & 0.6989 & 0.2826 \\
        GLM-S
        & 0.6426 & \textbf{0.6104} & 0.3784 & 0.6846 & 0.2768 \\
        \midrule
        \multicolumn{6}{l}{\textit{Without Reasoning}} \\
        GLM-H
        & \textbf{0.6511} & 0.6016 & \underline{0.3780} & \textbf{0.7276} & \textbf{0.2942} \\
        GLM-S
        & \underline{0.6497} & 0.6004 & \textbf{0.3773} & \underline{0.7204} & \underline{0.2913} \\
        \bottomrule
    \end{tabular}
    \caption{Effect of explicit reasoning requirements on GLM-based
    dual-dimensional critique performance on 1,883 DFEW samples.
    GLM-H and GLM-S denote hard-label and soft-label risk-based
    selection, respectively. The human budget is set to 20\%.}
    \label{tab:reasoning_critique}
\end{table*}

\subsection{Analyses of Reasoning in Critique}

To further investigate the effect of explicit reasoning requirements
on the critique process, we conduct an additional experiment using
GLM as the critic on 1,883 valid samples initially annotated by
InternVL3.5-8B. Specifically, we compare two prompting settings:
with and without explicit reasoning requirements. Under each
setting, GLM produces both hard-label risk scores (GLM-H) and
soft-label risk scores (GLM-S). All other experimental settings,
including the evaluation protocol and review budget, are kept
consistent to ensure a fair comparison.

As shown in Table~\ref{tab:reasoning_critique}, all four critique
strategies substantially improve the initial annotation quality
of Intern. In particular, the corrected Accuracy increases from
0.5057 to at least 0.6426, while Macro-F1 improves from 0.4001
to at least 0.6004. Meanwhile, JSD decreases from 0.4842 to
approximately 0.378, indicating better alignment with human
emotion distributions. These results demonstrate that GLM-based
critique can effectively identify potentially erroneous annotations
and improve annotation quality through budget-aware sample
selection, regardless of whether explicit reasoning is required.

A closer comparison reveals that explicitly requiring reasoning
does not consistently improve critique performance. Without
explicit reasoning, GLM-H achieves the highest Accuracy of
0.6511, together with the best Precision@B and Recall@B of
0.7276 and 0.2942, respectively. Similarly, GLM-S without
reasoning achieves an Accuracy of 0.6497 and P@B/R@B values
of 0.7204 and 0.2913, all higher than their corresponding
reasoning-enabled counterparts. Moreover, both no-reasoning
strategies achieve slightly lower JSD values. These findings
suggest that explicitly generating reasoning steps does not
necessarily help the critic identify annotation errors more
effectively. In this experiment, directly assessing the annotation
results without an explicit reasoning requirement leads to more
effective risk ranking and slightly better overall correction
performance.

Nevertheless, explicit reasoning provides some benefits in
specific aspects. Notably, GLM-S with reasoning achieves the
highest Macro-F1 of 0.6104, outperforming the other three
critique strategies. This suggests that explicit reasoning may
help the critic identify errors affecting less frequent emotion
categories, thereby improving class-balanced annotation quality.
However, this advantage does not translate into better risk
screening performance, as its P@B and R@B remain lower than
those obtained without explicit reasoning.

Finally, comparing the two critique dimensions reveals that
GLM-H generally achieves better Accuracy, Precision@B, and
Recall@B than GLM-S under both prompting settings. This
indicates that hard-label critique is more effective at prioritizing
categorically incorrect annotations. In contrast, GLM-S with
reasoning achieves the best Macro-F1, while GLM-S without
reasoning obtains the lowest JSD, suggesting that soft-label
critique can provide complementary benefits in distribution-level
annotation correction.

Overall, these results indicate that explicit reasoning is beneficial
for some aspects of annotation assessment but does not provide
consistent improvements in the critique process. Unlike the
initial annotation experiment, where reasoning-enabled prompting
improves categorical annotation quality, its benefits are less
evident when the model is used as a critic. Therefore, the
necessity of explicit reasoning should be considered separately
for annotation and critique tasks, rather than assuming that
the same prompting strategy is optimal for both.

\subsection{Downstream Training}
\label{sec:training}

\begin{table*}[t]
    \centering
    \small
    \setlength{\tabcolsep}{12pt}
    \renewcommand{\arraystretch}{1.2}
    \begin{tabular}{lcccc}
        \toprule
        \multirow{2}{*}{\textbf{Supervision}}
        & \multicolumn{2}{c}{\textbf{FERV39K}}
        & \multicolumn{2}{c}{\textbf{MAFW}} \\
        \cmidrule(lr){2-3} \cmidrule(lr){4-5}
        & \textbf{UAR} & \textbf{WAR}
        & \textbf{UAR} & \textbf{WAR} \\
        \midrule
        Original Hard Labels
        & \textbf{35.82} & \textbf{46.82} & \textbf{32.49} & \textbf{44.59} \\
        RACR (50\% Budget)
        & 28.69 & 40.16 & 28.02 & 40.78 \\
        RACR (100\% Budget)
        & \underline{31.27} & \underline{42.40} & \underline{30.25} & \underline{43.57} \\
        \bottomrule
    \end{tabular}
    \caption{Downstream classification performance of Former-DFER under different supervision settings on FERV39K and MAFW.Note that the human review budget is an Oracle Correction Simulation, which adjusts the weight of the ground-truth category without fully recovering the underlying human-annotated emotion distributions.}
    \label{tab:downstream_training}
\end{table*}

To further investigate the downstream utility of RACR-generated
soft labels, we conduct additional DFER training experiments
using Former-DFER, a representative architecture in the DFER
field. Experiments are performed on FERV39K and MAFW, with
four different supervision settings considered for each dataset.

Specifically, the first setting uses the original human-annotated
hard labels to train the model, serving as the baseline.
The remaining three settings employ soft labels constructed
through the proposed RACR pipeline under different simulated
human review budgets of 20\%, 50\%, and 100\%, respectively.
In these settings, we adopt an \textit{Oracle Correction Simulation}
to approximate the effect of human review. Specifically, samples
selected for correction according to their estimated error risks
have their ground-truth categories assigned higher distribution
weights, while the weights of the other categories are
correspondingly reduced. The resulting targets remain soft-label
distributions rather than being directly replaced with one-hot
vectors. Samples outside the selected review budget retain
their original MLLM-generated soft labels. This procedure
allows us to investigate how different levels of risk-guided
correction affect the downstream performance of DFER models.

The training protocols follow the standard evaluation settings
of the two datasets. For FERV39K, we adopt its official
training-test split. The labels of all training samples are
replaced with the corresponding soft labels constructed under
each experimental setting, while the original hard labels of
the test samples are retained for evaluation. For MAFW, we
follow its five-fold cross-validation protocol. In each fold,
the training samples are assigned the corresponding constructed
soft labels, whereas the original hard labels of the test samples
remain unchanged. This ensures that the test annotations are
not involved in model training.

For soft-label training, the generated emotion distributions
are directly used as supervision targets, and the
Kullback--Leibler (KL) divergence is adopted as the loss
function. For the hard-label baseline, the original
hard-label supervision is retained. We evaluate the
downstream classification performance using Unweighted
Average Recall (UAR) and Weighted Average Recall (WAR),
following the evaluation protocol of Former-DFER.
Higher values of both metrics indicate better classification
performance.

As shown in Table~\ref{tab:downstream_training}, the original hard-label supervision consistently achieves the best performance on both FERV39K and MAFW. Although the RACR-generated soft labels do not surpass the hard-label baseline, an interesting trend can be observed as the simulated review budget increases. Specifically, increasing the budget from 50\% to 100\% improves UAR and WAR from 28.69\% to 31.27\% and from 40.16\% to 42.40\% on FERV39K, respectively. Similar improvements are observed on MAFW, where UAR increases from 28.02\% to 30.25\% and WAR increases from 40.78\% to 43.57\%. These consistent improvements suggest that risk-guided soft-label correction can positively influence downstream model training as more samples are selected for correction. Nevertheless, the performance gap between soft-label and hard-label supervision indicates that the current soft-label construction and correction strategy still has room for improvement. In particular, our correction process relies on an Oracle Correction Simulation, which adjusts the weight of the ground-truth category without fully recovering the underlying human-annotated emotion distributions. Consequently, the corrected soft labels may still retain annotation noise and distributional discrepancies. Overall, these experiments provide preliminary evidence of the downstream usability of RACR-generated soft labels and suggest the potential benefit of more comprehensive human-guided soft-label refinement.

\section{Limitations and Discussion}
\label{sec:discussion}

Despite the promising results, this study has several limitations. First, due to computational constraints, all three deployed MLLMs are relatively lightweight models with fewer than 10B parameters, which may limit their annotation and critique capabilities. Future work could explore larger-scale models to investigate whether stronger reasoning and visual understanding capabilities can further improve annotation reliability. Second, although we evaluate four risk aggregation strategies, none consistently outperforms the strongest single-critic strategy. This may be attributed to suboptimal aggregation designs or the limited benefits of model ensembling under the current experimental settings. Nevertheless, Rank-based aggregation achieves the best over-all performance among the four aggregation strategies, suggesting that relative risk rankings may provide a promising direction for combining heterogeneous critics. Third, Owing to time and human resource constraints, the human review process in this study is implemented through a simulation rather than actual human intervention. Future work will explore the integration of real human review into the proposed framework to further improve the quality of soft-label construction.

\section{Code and Data Availability}
\label{sec:code}

To facilitate reproducibility and further research, we provide
the source code and experimental data of RACR in an anonymized
repository. The repository includes the relevant implementation
and data used in our experiments. All materials are available at:
\url{https://anonymous.4open.science/r/RACR-4050/}.

\end{document}